\documentclass[letterpaper]{article} 
\usepackage{aaai2027}  
\usepackage[hyphens]{url}  
\usepackage{graphicx} 
\usepackage{natbib}  
\usepackage{caption} 
\usepackage{algorithm}
\usepackage{algorithmic}

\usepackage{amsfonts}
\usepackage{amsmath}
\usepackage{caption}
\usepackage{newfloat}
\usepackage{listings}
\DeclareCaptionStyle{ruled}{labelfont=normalfont,labelsep=colon,strut=off} 
\floatstyle{ruled}
\newfloat{listing}{tb}{lst}{}
\floatname{listing}{Listing}

\usepackage{booktabs}

\title{TransFont: Learning Transparent Typography from a Single Example with Controllable Boundary Stylization}
\author{
    Wuyang Luo\textsuperscript{\rm 1,2}\corresponding,
    Yiwei Qu\textsuperscript{\rm 1},
    Su Yang\textsuperscript{\rm 3}
}
\affiliations{
    \textsuperscript{\rm 1}Dalian University of Technology\\
    \textsuperscript{\rm 2}State Key Laboratory of Integrated Services Networks, Xidian University\\
    \textsuperscript{\rm 3}Shanghai Key Laboratory of Intelligent Information Processing, Fudan University\\
}

\begin{document}

\maketitle

\begin{abstract}
Existing artistic typography generation methods are primarily designed for RGB image synthesis, overlooking transparency and thus limiting their applicability in real-world graphic design. Without an alpha channel, the generated results cannot be seamlessly composited onto arbitrary backgrounds or faithfully represent semi-transparent artistic materials, such as bubbles, liquids, and flames. However, this task remains challenging due to the extreme scarcity of high-quality RGBA assets, the difficulty of jointly generating appearance and transparency aligned with arbitrary shapes, and the need to model expressive yet controllable boundary variations. To address these challenges, we propose \emph{\textbf{TransFont}}, a novel framework for learning transparent typography from a single example with controllable boundary stylization. Specifically, we first introduce a single-exemplar data expansion pipeline that automatically constructs style-consistent RGBA training samples from a single transparent asset, enabling style learning under extremely limited data availability. We then develop a unified appearance-transparency generation framework that jointly models RGB appearance and alpha transparency within a unified latent representation, producing structurally aligned RGBA outputs conditioned on arbitrary shape masks. Furthermore, we introduce a controllable boundary deformation scheme equipped with a \emph{Boundary Stylization Guidance (BSG)} mechanism, which learns
material-aware boundary variations and enables continuous control over
boundary stylization strength. Extensive experiments demonstrate that \emph{TransFont} effectively learns reusable transparent typography styles from a single RGBA material, generating high-quality and style-consistent RGBA assets with flexible control over boundary deformation.
\end{abstract}


\begin{links}
    \link{Project Page}{https://transfont.github.io/}
\end{links}

\section{Introduction}

Artistic typography has become an indispensable visual element in modern graphic design \cite{hsu2023posterlayout}, advertising \cite{xu2026design}, and digital content creation \cite{zhao2025utdesign}. By transforming ordinary text into visually appealing artistic styles, typography generation enables expressive visual designs while preserving the readability of the underlying glyphs. Benefiting from recent advances in diffusion models \cite{ho2020denoising,rombach2022high}, a variety of methods have demonstrated impressive capabilities in generating artistic typography with diverse visual styles from textual \cite{wang2023anything,mu2024fontstudio} or visual guidance \cite{shi2025fonts,luo2026fontcrafter}. 
Despite these remarkable advances, existing methods are primarily designed for RGB image synthesis, overlooking the transparency information that is essential in practical design workflows. Since the generated typography is represented as opaque RGB images, it cannot be seamlessly composited onto arbitrary backgrounds without additional background removal, significantly limiting its usability in real-world applications. More importantly, RGB representations are inherently incapable of modeling a wide range of semi-transparent artistic materials, such as smoke, liquids, flames, bubbles, crystals, and plastics, whose visual appearance depends not only on color but also on transparency. 

\begin{figure}[t]
    \centering
    \includegraphics[width=8.2cm, trim=2 2 2 2, clip]{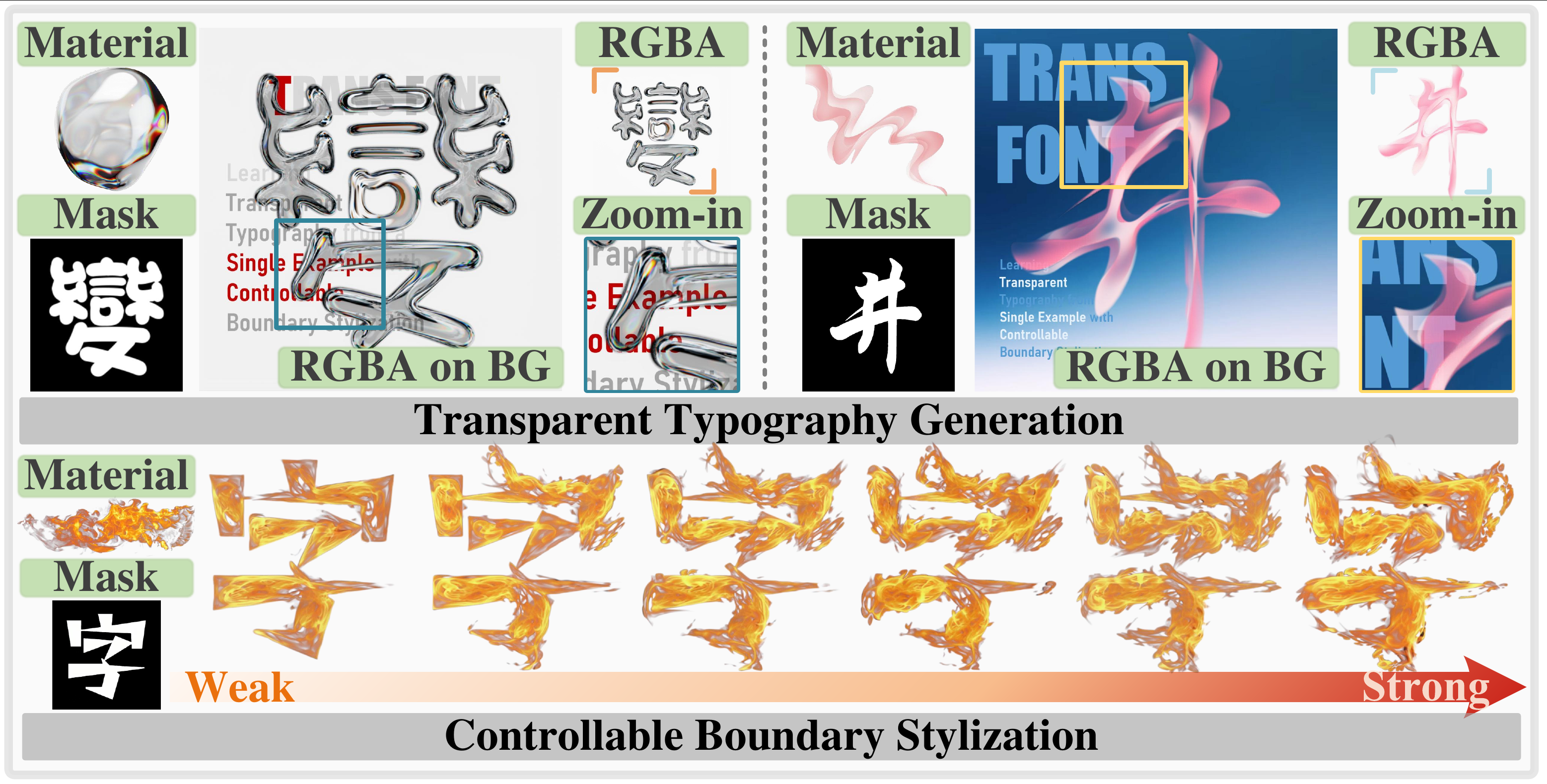}
    \caption{The proposed \emph{TransFont} generates high-quality artistic typography from a given transparent material and enables effective control over boundary stylization strength.}
    \label{fig:teaser}
\end{figure}


However, transparent typography generation involves several unique challenges beyond conventional RGB synthesis. First, high-quality transparent artistic assets are extremely scarce. Unlike ordinary artistic typography, transparent materials are difficult to collect at scale, and each carefully designed transparent style often exists as only a single RGBA exemplar, making conventional data-driven training infeasible. Second, transparent typography requires jointly generating RGB appearance and alpha transparency that are both spatially aligned with the target glyph. Treating appearance and transparency as separate generation tasks often leads to misaligned structures, degrading compositing quality and failing to fully exploit the strong generative prior learned by existing RGB image generation models. Third, artistic styles are characterized not only by their appearance but also by distinctive boundary geometries. For example, flames exhibit dynamic flickering contours, smoke presents soft irregular boundaries, and liquids display fluid edge deformations. Overly smooth boundaries fail to convey sufficient stylistic expressiveness, whereas excessive deformation may compromise glyph readability. Therefore, transparent typography generation requires a mechanism that enables flexible control over boundary stylization according to user preferences. 

To address these challenges, we propose \emph{\textbf{TransFont}}, a framework that enables transparent typography creation from a single RGBA material exemplar with flexible control over boundary stylization. Instead of relying on large-scale RGBA datasets, \emph{TransFont} learns reusable transparent styles from a single RGBA reference material and generalizes them to arbitrary target shapes. To achieve this, we first develop a single-exemplar data expansion pipeline that automatically constructs shape-diverse and style-consistent RGBA training samples from a single transparent asset. Specifically, the material is converted into a flow-guided stroke library, from which pseudo glyphs are constructed through random transformations and composition. Based on these pseudo training samples, we introduce a unified appearance-transparency generation framework that jointly models RGB appearance and alpha transparency through a unified spatial representation, producing structurally aligned RGBA outputs conditioned on arbitrary input shapes. This design preserves the original architecture of existing image generation models while fully exploiting their generative capabilities for transparent material synthesis. Furthermore, we introduce a boundary deformation model equipped with a \emph{Boundary Stylization Guidance (BSG)} mechanism, which learns material-aware boundary variations and enables controllable transformation of input shapes. By adjusting the deformation strength during inference, \emph{BSG} provides fine-grained control over boundary stylization, achieving a flexible balance between stylistic expressiveness and glyph readability. 
These capabilities are illustrated in Figure~\ref{fig:teaser}, where
\emph{TransFont} demonstrates transparent typography generation and
controllable boundary stylization across diverse materials and shapes.
Our contributions are summarized as follows: 
\begin{itemize}
    \item We introduce \emph{TransFont}, a data-efficient framework for transparent typography style learning, which enables style transfer from a single RGBA exemplar without requiring large-scale transparent datasets.
    \item We develop a unified RGBA generation strategy and a \emph{Boundary Stylization Guidance (BSG)} mechanism, achieving spatially aligned RGB-alpha synthesis and controllable boundary deformation with a flexible balance between style expression and glyph preservation.
    \item Extensive experiments demonstrate that \emph{TransFont} generates
high-quality, style-consistent transparent assets and extends beyond
typography to diverse shapes, including logos and hand-drawn sketches.
\end{itemize}

\section{Related Works}
\subsection{Artistic Typography Generation}

Artistic typography generation aims to render target glyphs with visually
compelling appearances while preserving legibility. Early methods mainly
formulate this problem as example-based text-effect transfer
~\cite{yang2017awesome,yang2018context,men2019dyntypo}.
For example, Awesome Typography~\cite{yang2017awesome} models effect
statistics for multi-scale texture synthesis and transfer. These methods are limited by exemplar-specific patterns and struggle with complex material styles. 
Subsequent learning-based approaches~\cite{yang2019tet,yang2019controllable,li2020fet,li2023compositional} improve the efficiency and generalization of artistic font synthesis.
SM-GAN~\cite{yang2019controllable}
models glyph-style correspondence with controllable deformation strength.
Despite improved generation quality, GAN-based methods remain limited for
complex structures and diverse material styles due to constrained capacity. 
More recently, large-scale diffusion models have significantly advanced the
diversity and controllability of artistic typography
~\cite{wang2023anything,he2023wordart,he2025metadesigner,mu2024fontstudio,
feng2026vitaglyph,shi2025fonts,luo2026fontcrafter}. 
Nevertheless, existing methods largely overlook transparent material modeling,
limiting their practical usability and material expressiveness.
To bridge this gap, our work explores transparent typography generation with
explicit modeling of appearance and alpha transparency.

\subsection{Image Generation with Transparency}
Transparent image generation seeks to synthesize RGB appearance together with an alpha matte. Early studies represented transparency as editable color-opacity layers or
generated foregrounds under controlled backgrounds before matte extraction
~\cite{bar2022text2live,hu2024diffumatting}. Diffusion-based layered generation further enables composable transparency: Text2Layer~\cite{zhang2023text2layer} and LayerDiff~\cite{huang2024layerdiff}
synthesize foreground-background layers jointly, while LayerDiffuse
~\cite{zhang2024transparent} introduces latent transparency for native RGBA
and multi-layer generation. Recent works explore controllable transparency generation via transparent
inpainting~\cite{dai2025trans}, multi-layer synthesis
~\cite{pu2025art}, and vector construction~\cite{song2025layertracer}.
Meanwhile, transparent video generation methods
~\cite{wang2025transpixeler,chen2026transanimate,dong2026video}
extend RGB-alpha modeling to temporal scenarios. These methods often require additional architectural designs or parameters and rely on large-scale RGBA datasets for training. 
Unlike general transparent image generation, our task additionally requires
shape-faithful generation and controllable material-aware boundary
stylization.

\begin{figure*}[!t]
    \centering
    \includegraphics[width=17.1cm, trim=2 2 2 2, clip]{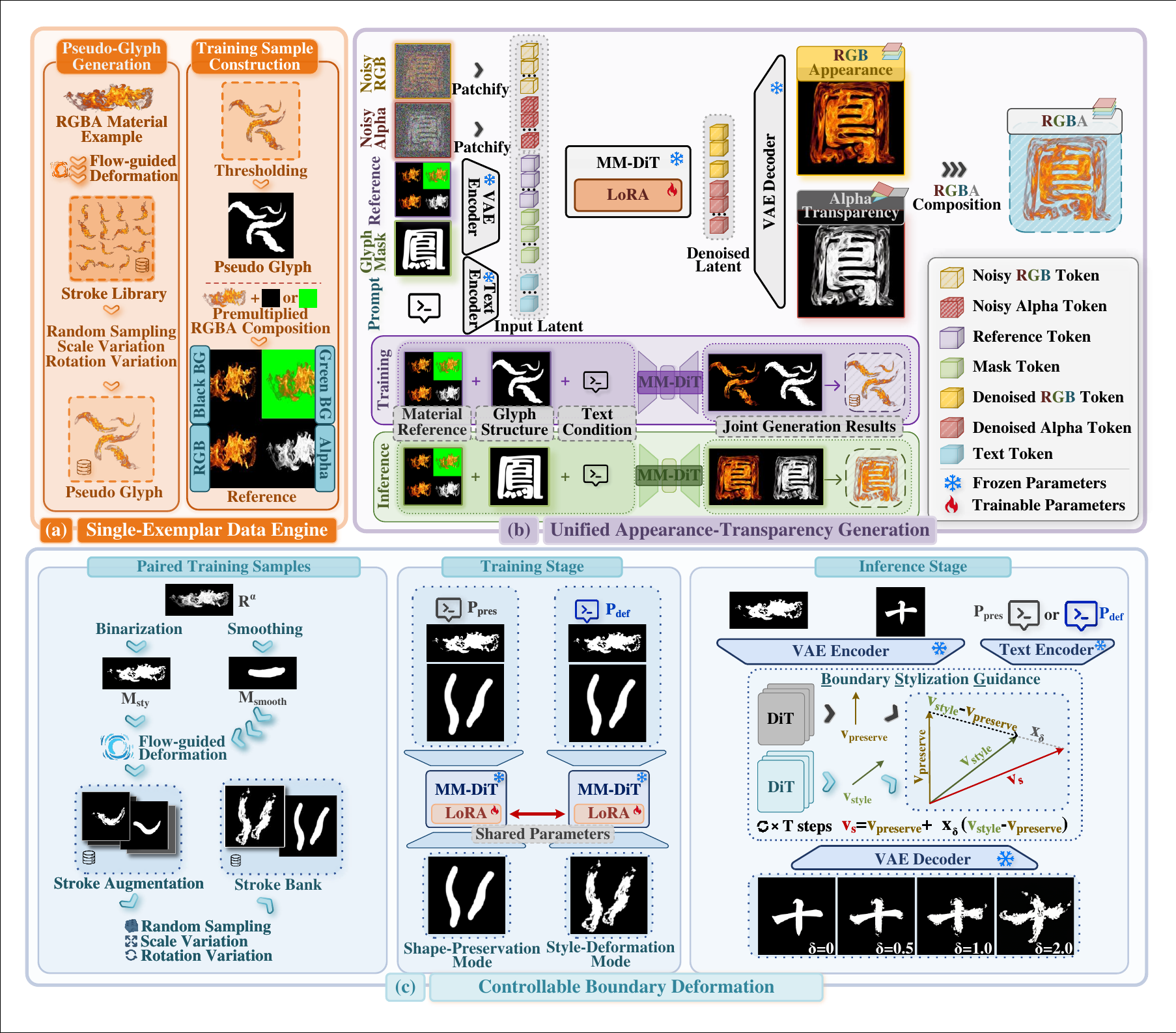}
    \caption{Overview of \emph{TransFont}. 
(a) Single-Exemplar Data Engine for constructing diverse RGBA training samples from a single
exemplar; 
(b) Unified Appearance-Transparency Generation for joint RGB and alpha synthesis;
(c) Controllable Boundary Stylization for adjustable material-aware boundary deformation.}
    \label{fig:overview}
\end{figure*}

\section{Method}
\subsection{Problem Formulation}

Given a single transparent RGBA material exemplar 
$\mathbf{R} \in \mathbb{R}^{H \times W \times 4}$,
represented as $\mathbf{R}=(\mathbf{R}^{rgb},\mathbf{R}^{\alpha})$,
where $\mathbf{R}^{rgb}$ and $\mathbf{R}^{\alpha}$ denote the RGB appearance and alpha transparency components, respectively,
our goal is to learn a reusable transparent style from the exemplar and synthesize RGBA outputs for arbitrary shapes. Specifically, a target shape (e.g., glyphs or logos) is represented as a binary mask 
$\mathbf{M} \in \{0,1\}^{H \times W}$.
We aim to learn a generative model $\mathcal{G}(\cdot)$ that transfers the learned style to the target shape:
\begin{equation}
    \mathbf{I}_{tar}=(\mathbf{I}_{tar}^{rgb},\mathbf{I}_{tar}^{\alpha})
    = \mathcal{G}(\mathbf{R}, \mathbf{M}),
\end{equation}
where $\mathbf{I}_{tar} \in \mathbb{R}^{H \times W \times 4}$ denotes the generated RGBA output. 
Furthermore, transparent materials often exhibit distinctive boundary characteristics, such as irregular flame contours or fluid-like edges. To enable controllable boundary stylization, we introduce a boundary deformation model $\mathcal{D}(\cdot)$ that learns material-aware boundary
variations and transforms the input mask according to the reference material:
\begin{equation}
    \mathbf{M}^{\delta}_{def}
    =
    \mathcal{D}(\mathbf{R}^{\alpha},\mathbf{M},\delta),
    \label{eq:boundary_deformation}
\end{equation}
where $\mathbf{M}^{\delta}_{def}$ denotes the stylized mask generated by
$\mathcal{D}(\cdot)$, and $\delta \geq 0$ is the deformation strength that
controls the degree of boundary deformation. By adjusting $\delta$, $\mathcal{D}(\cdot)$ provides continuous control over boundary variation, enabling a flexible balance between preserving the original shape structure and introducing material-specific stylization. 
The overall generation process is formulated by composing the boundary
deformation model and the RGBA generation model:
\begin{equation}
    \mathbf{I}_{tar}^{\delta}
    =
    \mathcal{G}\left(\mathbf{R},\mathbf{M}^{\delta}_{def}\right)
    =
    \mathcal{G}\left(\mathbf{R},\mathcal{D}(\mathbf{R}^{\alpha},\mathbf{M},\delta)\right),
    \label{eq:overall_generation}
\end{equation}

\subsection{Overview}

To achieve the above objective, \emph{TransFont} adopts a decoupled framework that separates material-aware shape deformation from appearance-transparency synthesis. As illustrated in Figure~\ref{fig:overview}, \emph{TransFont} incorporates three key designs:
(1) a single-exemplar data engine for constructing shape-diverse training data from a single RGBA exemplar;
(2) a unified appearance-transparency generation model for transferring material styles to arbitrary target shapes and synthesizing high-quality RGBA outputs; and
(3) a boundary deformation model equipped with \emph{Boundary Stylization Guidance (BSG)} for controllable shape transformation.
For each transparent material exemplar, we train a dedicated \emph{TransFont} system using only the given exemplar. During inference, the boundary deformation model first transforms the original smooth shape according to the characteristics of the reference material, and the resulting stylized mask with a specified deformation strength is subsequently used for RGBA synthesis. Through this decoupled design, \emph{TransFont} enables flexible boundary stylization while preserving the texture and boundary patterns of the reference material.

\subsection{Single-Exemplar Data Engine}

High-quality transparent RGBA materials are scarce and difficult to collect.
Unlike conventional RGB textures, transparent materials often require careful
manual design with professional software to capture complex
interactions between appearance and opacity. Consequently, a specific
transparent style is typically available only as a single carefully crafted
RGBA exemplar, making it difficult to obtain multiple samples with identical
material characteristics. Directly training on a single RGBA exemplar tends to entangle material
properties with its original geometry, limiting generalization to unseen
target shapes. To address this issue, we introduce a
\emph{Single-Exemplar Data Engine}, as illustrated in Figure~\ref{fig:overview}(a),
which converts a single RGBA exemplar into a large collection of
shape-diverse and style-consistent training samples.
The key idea is to decouple material characteristics from spatial
configurations by synthesizing diverse shapes while preserving the original
appearance and transparency.

\paragraph{Pseudo-Glyph Generation.}
Given a single RGBA exemplar
$\mathbf{R}=(\mathbf{R}^{rgb},\mathbf{R}^{\alpha})$,
we first expand its geometric diversity through flow-guided deformation.
Specifically, nonlinear deformation fields with different strengths and
directions are applied to $\mathbf{R}^{rgb}$ to generate diverse material
strokes while preserving the intrinsic style. These deformed strokes form a
stroke library for constructing complex shapes. To maintain RGB-alpha consistency, the same deformation operations are applied
to $\mathbf{R}^{\alpha}$, producing paired RGBA strokes. We then randomly
sample multiple strokes from the library, apply random scaling and rotation,
and arrange them on an empty canvas while avoiding overlaps. The composed
strokes form pseudo glyphs with diverse structures, simulating complex shapes
such as characters and logos. This process effectively disentangles material
style from spatial arrangement and provides a shape-diverse training set
under a fixed material style.

\paragraph{Reference Image Construction.}
During inference, users only provide the original transparent material
exemplar. Therefore, we construct a four-panel reference representation
directly from the given RGBA material:
$\mathbf{R}^{ref}=\mathrm{Quad}
(\mathbf{R}^{black},\mathbf{R}^{green},
\mathbf{R}^{rgb},\mathrm{Rep}_{3}(\mathbf{R}^{\alpha}))$,
where $\mathbf{R}^{black}$ and $\mathbf{R}^{green}$ denote the material
appearance composited with black and green backgrounds, respectively. They are
generated using $\mathbf{R}^{C}
=
\mathbf{R}^{rgb}\odot\mathbf{R}^{\alpha}
+
\mathbf{C}\odot(1-\mathbf{R}^{\alpha})$,
where $\mathbf{C}$ represents the background color. The black-background view
highlights the visible material appearance, while the green-background view
reveals subtle semi-transparent boundaries. $\mathbf{R}^{rgb}$ preserves the
intrinsic RGB appearance of the material, and
$\mathrm{Rep}_{3}(\mathbf{R}^{\alpha})$ replicates the single-channel alpha map
into three channels to provide compatible explicit opacity information. Together, these four views provide a holistic representation of material
appearance and transparency, enabling the model to capture both visual
characteristics and opacity properties of the reference material.

\begin{figure*}[!t]
    \centering
    \includegraphics[width=17.1cm, trim=5 5 5 5, clip]{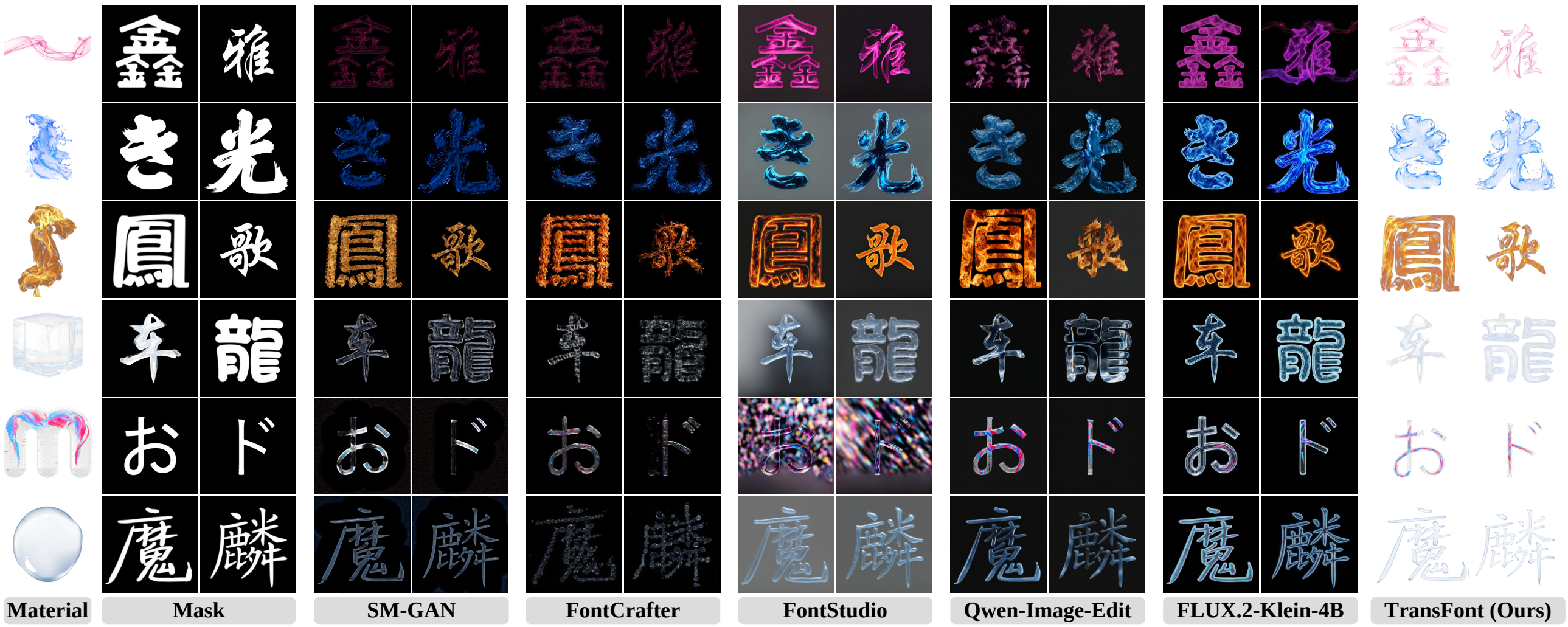}
    \caption{Visual comparison with existing methods.}
    \label{fig:exp_sota}
\end{figure*}

\begin{table*}[t]
\centering
\scriptsize
\setlength{\tabcolsep}{3.0pt}
\resizebox{\textwidth}{!}{
\begin{tabular}{lccccccccccccccc}
\toprule
Method & \multicolumn{3}{c}{Bubble} & \multicolumn{3}{c}{Flame} & \multicolumn{3}{c}{Glass} & \multicolumn{3}{c}{Ice} & \multicolumn{3}{c}{Tape} \\
\cmidrule(lr){2-4}
\cmidrule(lr){5-7}
\cmidrule(lr){8-10}
\cmidrule(lr){11-13}
\cmidrule(lr){14-16}
& FID$_p\downarrow$ & CLIP$_p\uparrow$ & SR$\uparrow$
& FID$_p\downarrow$ & CLIP$_p\uparrow$ & SR$\uparrow$
& FID$_p\downarrow$ & CLIP$_p\uparrow$ & SR$\uparrow$
& FID$_p\downarrow$ & CLIP$_p\uparrow$ & SR$\uparrow$
& FID$_p\downarrow$ & CLIP$_p\uparrow$ & SR$\uparrow$ \\
\midrule

FontCrafter
& 1.07 & 0.34 & 76.8
& 4.81 & 0.43 & 79.8
& 2.14 & 0.43 & 78.2
& 1.30 & 0.51 & 79.1
& 1.28 & 0.54 & 78.9 \\

FontStudio
& 14.08 & 0.50 & 80.5
& 9.35 & 0.46 & 84.3
& 9.38 & 0.44 & 82.2
& 10.65 & 0.50 & 83.8
& 18.67 & 0.42 & 83.1 \\

SM-GAN
& 4.03 & 0.51 & 68.2
& 8.09 & 0.49 & 56.4
& 5.36 & 0.48 & 59.0
& 1.97 & 0.58 & 67.5
& 0.64 & 0.65 & 65.8 \\

Qwen-Image-Edit
& 2.95 & 0.41 & 81.2
& 8.74 & 0.45 & 85.8
& 3.05 & 0.43 & 85.7
& 9.06 & 0.50 & 87.2
& 11.79 & 0.56 & 85.0 \\

FLUX.2-Klein-4B 
& 16.26 & 0.38 & 76.7
& 6.89 & 0.47 & 80.1
& 4.92 & 0.44 & 78.9
& 4.04 & 0.52 & 82.8
& 4.74 & 0.57 & 79.4 \\

TransFont (Ours)
& \textbf{0.99} & \textbf{0.81} & \textbf{94.5}
& \textbf{0.45} & \textbf{0.86} & \textbf{95.1}
& \textbf{1.74} & \textbf{0.69} & \textbf{94.6}
& \textbf{1.18} & \textbf{0.69} & \textbf{95.6}
& \textbf{0.10} & \textbf{0.78} & \textbf{95.5} \\

\bottomrule
\end{tabular}}
\caption{
Quantitative comparison across different transparent material categories.
 ($\uparrow$: Higher is better; $\downarrow$: Lower is better)
}
\label{tab:comp}
\end{table*}

\subsection{Unified Appearance-Transparency Generation}

Large-scale image generation models are predominantly designed for RGB
synthesis. Extending them to transparent image generation typically requires
architectural modifications to accommodate the additional alpha channel,
introducing extra parameters and potentially weakening the original RGB
generation prior. To address this issue, we formulate RGBA synthesis as a
unified appearance-transparency generation task, where RGB appearance and
alpha transparency are jointly modeled within the original RGB generation
framework, as illustrated in
Figure~\ref{fig:overview}(b). Specifically, given a pseudo glyph
$\mathbf{R}_{p}=(\mathbf{R}^{rgb}_{p},\mathbf{R}^{\alpha}_{p})$,
we first convert its alpha component into a binary shape condition:
$\mathbf{M}_{p}=\mathbb{I}(\mathbf{R}_{p}^{\alpha}>\tau)$,
where $\tau$ denotes a predefined threshold. This conversion follows
practical scenarios, where user-provided shape conditions are typically
binary masks rather than continuous opacity maps. The binary mask is further
converted into an RGB-compatible representation through channel replication:
$\mathrm{Rep}_{3}(\mathbf{M}_{p})$.

During training, the RGB appearance
$\mathbf{R}^{rgb}_{p}$ and alpha transparency
$\mathrm{Rep}_{3}(\mathbf{R}^{\alpha}_{p})$ are jointly modeled as a unified generation target.
Specifically, we construct two noise latent sequences
$\mathbf{z}^{rgb}_{t}$ and $\mathbf{z}^{\alpha}_{t}$ for RGB appearance and
alpha transparency, respectively, and concatenate them to form a joint latent
representation:
$\mathbf{z}_{t}=[\mathbf{z}^{rgb}_{t};\mathbf{z}^{\alpha}_{t}]$.
The reference image $\mathbf{R}^{ref}$, shape condition
$\mathrm{Rep}_{3}(\mathbf{M}_{p})$, and text prompt are encoded by the
corresponding pretrained encoders into visual, shape, and text tokens,
denoted as $\mathbf{c}_{ref}$, $\mathbf{c}_{M}$, and $\mathbf{c}_{txt}$,
respectively. These condition tokens, together with the joint latent
representation $\mathbf{z}_{t}$, are fed into the generator to predict the
flow velocity. The shared shape condition $\mathbf{c}_{M}$ provides
consistent structural guidance for both RGB appearance and alpha transparency
generation. The pretrained generator is fine-tuned with LoRA~\cite{hu2021lora} by optimizing velocity prediction under the standard flow-matching objective~\cite{lipman2022flow}:
\begin{equation}
    \mathcal{L}_{FM}^{G}
    =
    \mathbb{E}_{t}
    \left[
    \left\|
    \mathcal{V}_{\theta}
    (
    \mathbf{z}_{t},
    t,
    \mathbf{c}_{ref},
    \mathbf{c}_{M},
    \mathbf{c}_{txt}
    )
    -
    (\mathbf{z}_{1}-\mathbf{z}_{0})
    \right\|_{2}^{2}
    \right],
\end{equation}
where $\mathcal{V}_{\theta}$ denotes the generator $\mathcal{G}$ parameterized by $\theta$, which predicts the velocity field.
$\mathbf{z}_{0}$ and $\mathbf{z}_{1}$
represent the noise and data latent states, respectively. 
The generated joint representation is finally separated into RGB and alpha
components, producing the transparent output
$\mathbf{I}_{tar}=(\mathbf{I}^{rgb}_{tar},\mathbf{I}^{\alpha}_{tar})$.
The generated three-channel alpha component is directly converted into a
single-channel grayscale alpha map, without any additional post-processing. 

\subsection{Controllable Boundary Deformation}

Practical input masks typically have smooth, regular boundaries that fail to capture the material-specific characteristics of transparent styles. Since boundaries define the visual identity of materials such as fire, smoke, and liquids, boundary variations are essential for expressive stylization. However, excessive deformation can distort the original shape and impair readability, necessitating controllable deformation.

To achieve this goal, we introduce a controllable boundary deformation mechanism
with two transformation modes: \emph{shape preservation} and \emph{style
deformation}, as illustrated in Figure~\ref{fig:overview}(c). 
The former mode learns to retain the original shape structure, while the latter
mode learns to transform smooth boundaries into material-specific variations.
These two modes are learned with different objectives to capture opposing
boundary transformation behaviors.
Specifically, given a transparent material exemplar $\mathbf{R}$, we extract a
binary mask $\mathbf{M}_{sty}$ by thresholding its alpha channel
$\mathbf{R}^{\alpha}$, preserving the intrinsic material-aware boundary
characteristics. We then smooth the boundary of $\mathbf{M}_{sty}$ to obtain
$\mathbf{M}_{smooth}$, which maintains the same core shape structure while
removing material-specific boundary variations. Consequently,
$\mathbf{M}_{sty}$ retains the original material stylization, whereas
$\mathbf{M}_{smooth}$ represents the regularized shape condition commonly used
during inference. 
Following the same pseudo-glyph construction strategy, we transform the two
mask types into corresponding pseudo-glyph masks
$\mathbf{M}_{sty}^{p}$ and $\mathbf{M}_{smooth}^{p}$ with diverse shapes.
Using these pseudo-glyph masks, the shared diffusion model learns the
\emph{shape preservation mode} under the preservation prompt
$\mathcal{P}_{pres}$:
$(\mathbf{M}_{smooth}^{p},\mathcal{P}_{pres})
\rightarrow \mathbf{M}_{smooth}^{p}$.
The shared diffusion model further learns the \emph{style deformation mode}
under the deformation prompt $\mathcal{P}_{def}$:
$(\mathbf{M}_{smooth}^{p},\mathcal{P}_{def})
\rightarrow \mathbf{M}_{sty}^{p}$. 
Both transformation modes are realized by the same diffusion model with
shared parameters and optimized through a single LoRA. During training, different prompts $\mathcal{P}_{pres}$ and $\mathcal{P}_{def}$ are used to activate the corresponding transformation behaviors.

During inference, we introduce a \emph{Boundary Stylization Guidance (BSG)}
mechanism to continuously adjust the degree of boundary deformation.
At each denoising step, the shared diffusion model is queried with the
shape preservation and style deformation prompts, producing two velocity
predictions $\mathbf{v}_{preserve}$ and $\mathbf{v}_{style}$ corresponding to
different transformation modes. The final velocity prediction is formulated
as:
\begin{equation}
    \mathbf{v}_{\delta}
    =
    \mathbf{v}_{preserve}
    +
    \delta
    (
    \mathbf{v}_{style}
    -
    \mathbf{v}_{preserve}
    ),
\end{equation}
where deformation strength $\delta \geq 0$ controls the degree of material-aware boundary stylization. Specifically, smaller values of $\delta$ favor the
shape-preserving behavior, while larger values progressively introduce
material-specific boundary variations. In this way, \emph{BSG} enables continuous control over the deformation strength, allowing flexible adjustment between shape fidelity and stylistic boundary expression.

\section{Experiments}

\noindent
\textbf{Implementation Details.}
We collect dozens of transparent material exemplars across five distinct material categories: bubbles, flames, glass, ice, and tape. For each exemplar, we construct a stroke
library containing 128 shape-diverse primitives. 
Both the unified appearance-transparency generation model and the boundary
deformation model are instantiated from FLUX.2-Klein-4B~\cite{flux2klein2026}
and fine-tuned with rank-16 LoRA. All training and inference
images are resized to a resolution of $1024 \times 1024$. We optimize the
LoRA parameters using AdamW with a constant learning rate of
$1 \times 10^{-4}$. All experiments are conducted on a single NVIDIA A100 GPU.

\subsection{Comparison with Existing Methods}
We compare \emph{TransFont} with three representative artistic typography
methods, including SM-GAN~\cite{yang2019controllable},
FontStudio~\cite{mu2024fontstudio}, and FontCrafter~\cite{luo2026fontcrafter},
which enable mask-guided shape control. We further compare with two
general-purpose image generation models, Qwen-Image-Edit~\cite{wu2025qwen} and
FLUX.2-Klein-4B~\cite{flux2klein2026}, by conditioning them on the same input masks, reference
materials, and carefully designed prompts. All baselines are evaluated using
their official implementations. 

\noindent
\textbf{Visual Comparison.} 
Qualitative comparisons are presented in Figure~\ref{fig:exp_sota}.
\emph{TransFont} achieves two advantages over existing methods. First, it
generates typography with higher style consistency to the reference material,
preserving visual characteristics such as texture patterns and color
distributions. Second, unlike methods that produce RGB outputs with background
interference, \emph{TransFont} directly generates transparent typography,
enabling more faithful expression of transparent material properties.

\noindent
\textbf{Quantitative Evaluation.} 
We evaluate generated results from two perspectives: style consistency and
human evaluation. For style consistency, we introduce two patch-based metrics.
Specifically, we extract local patches from reference materials and generated
typography, and compute Fr\'echet Inception Distance (FID)~\cite{heusel2017gans} between the two
patch distributions, denoted as FID$_p$. Lower FID$_p$ indicates closer
material statistics. We also calculate pairwise CLIP similarity~\cite{radford2021learning} between
reference and generated patches, denoted as CLIP$_p$, to measure visual
alignment. 
For human evaluation, we conduct a user study using Success Rate (SR) as the
metric. Participants evaluate anonymized typography results with the same
glyph and reference material from different methods, judging whether each
result successfully reproduces the target transparent material style.
Table~\ref{tab:comp} shows that \emph{TransFont} consistently outperforms all
baselines across different materials.

\begin{figure}[t]
    \centering
    \includegraphics[width=8.2cm, trim=2 2 2 2, clip]{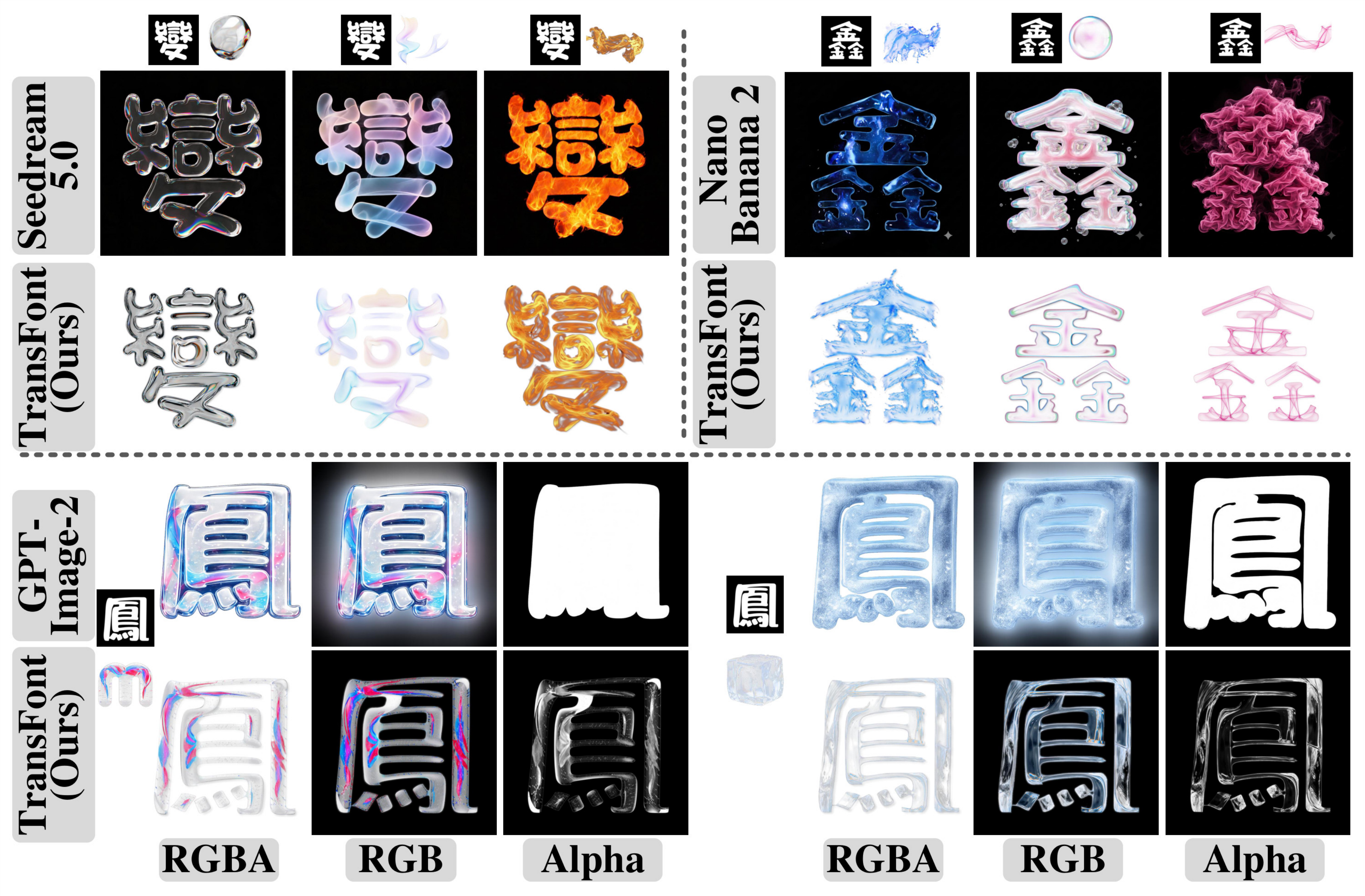}
    \caption{Comparison with commercial models.}
    \label{fig:exp_llm}
\end{figure}

\subsection{Comparison with Commercial Models}
We further compare \emph{TransFont} with recent closed-source commercial image
generation models, including Seedream 5.0, Nano Banana 2, and GPT-Image-2,
as shown in Fig.~\ref{fig:exp_llm}. Benefiting from large-scale visual priors,
these models can generate visually appealing typography. However, they
struggle to faithfully reproduce material styles and capture
material-dependent transparency. Although GPT-Image-2 supports RGBA output,
its alpha channel mainly serves as foreground-background separation rather
than modeling realistic opacity variations. In contrast, \emph{TransFont}
faithfully reproduces material-specific visual properties and generates RGBA
typography with realistic opacity structures.

\begin{figure}[t]
    \centering
    \includegraphics[width=8.2cm, trim=5 5 5 5, clip]{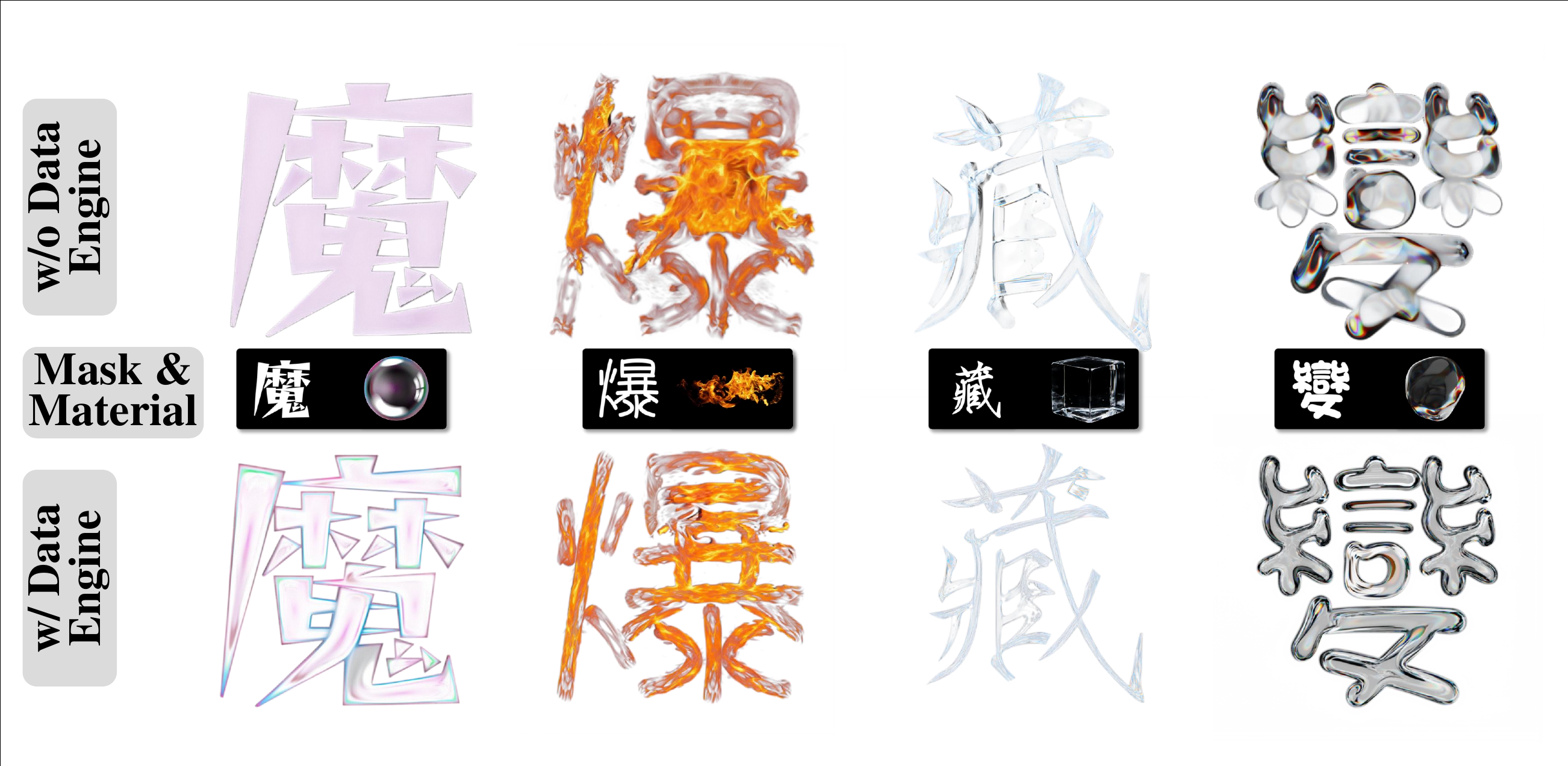}
    \caption{Ablation study of the Data Engine.}
    \label{fig:exp_data_engine}
\end{figure}

\subsection{Ablation Studies}
\noindent
\textbf{Effectiveness of Data Engine.}
We evaluate the Data Engine by removing it (``w/o Data Engine'') and directly
fine-tuning from a single exemplar with only basic rotation and scaling
augmentations, without pseudo glyph construction. The model without the Data
Engine is trained for 1000 steps (\textasciitilde 7 hours), while the model with the Data
Engine only requires 200 steps (\textasciitilde 1.4 hours). As shown in
Figure~\ref{fig:exp_data_engine}, removing the Data Engine significantly degrades the
generation quality, causing structural mismatches and material-style
inconsistencies. This demonstrates that the Data Engine effectively transforms
limited single-exemplar supervision into diverse and style-consistent training
samples.

\begin{figure}[t]
    \centering
    \includegraphics[width=8.2cm, trim=2 2 2 2, clip]{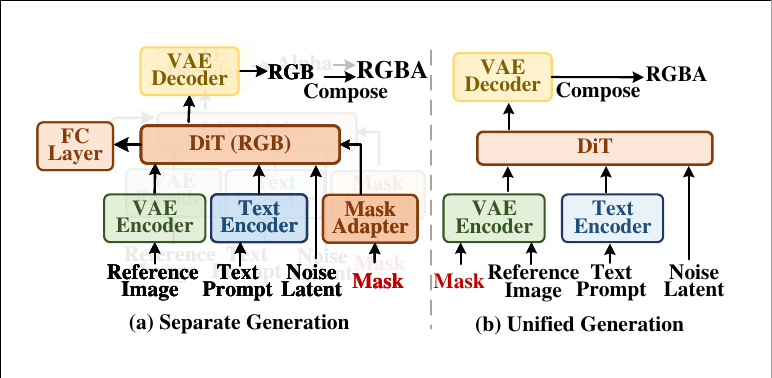}
    \caption{Separate and Unified Generation strategies.}
    \label{fig:mask_adapter}
\end{figure}

\begin{figure}[t]
    \centering
    \includegraphics[width=8.2cm, trim=5 5 5 5, clip]{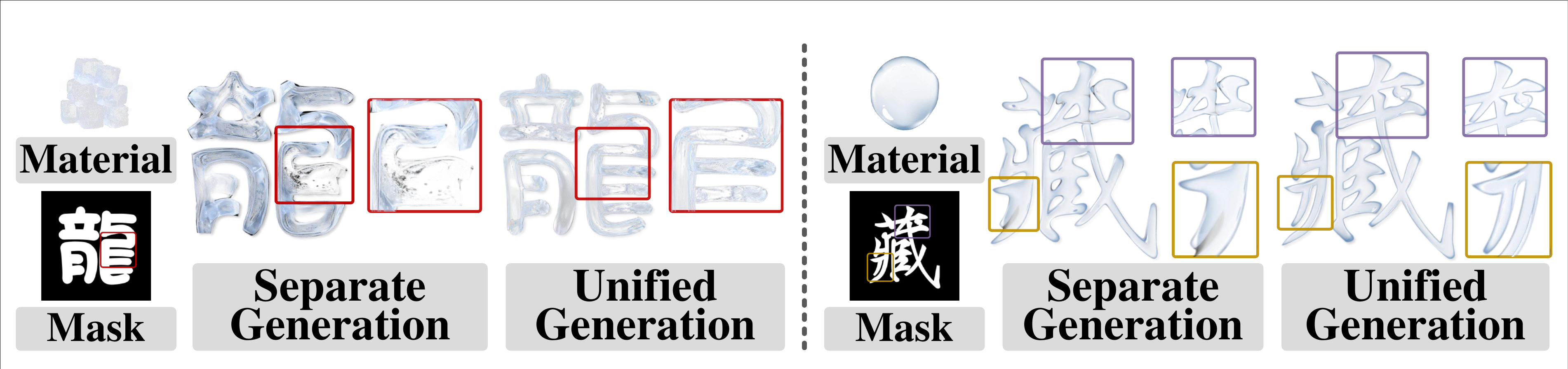}
    \caption{Qualitative comparison of different strategies.}
    \label{fig:exp_adapter}
\end{figure}

\noindent
\textbf{Effectiveness of Unified Generation.}
We compare two RGB-alpha generation strategies, Separate Generation and Unified
Generation, as illustrated in Figure~\ref{fig:mask_adapter}. In Separate
Generation, RGB appearance and alpha transparency are generated independently,
with mask adapters~\cite{luo2026fontcrafter} injecting shape conditions to
preserve their structural alignment. In contrast, Unified Generation jointly
encodes RGB and alpha into a shared representation and uses the glyph mask as a
reference for spatial control. As shown in Figure~\ref{fig:exp_adapter},
Separate Generation may produce inconsistent boundaries between appearance and
transparency, leading to structural misalignment and degraded material
expression. By jointly modeling RGB and alpha, Unified Generation better
preserves glyph structures and maintains appearance-transparency
correspondence, resulting in more coherent RGBA typography generation.

\begin{figure}[t]
    \centering
    \includegraphics[width=8.2cm, trim=5 5 5 5, clip]{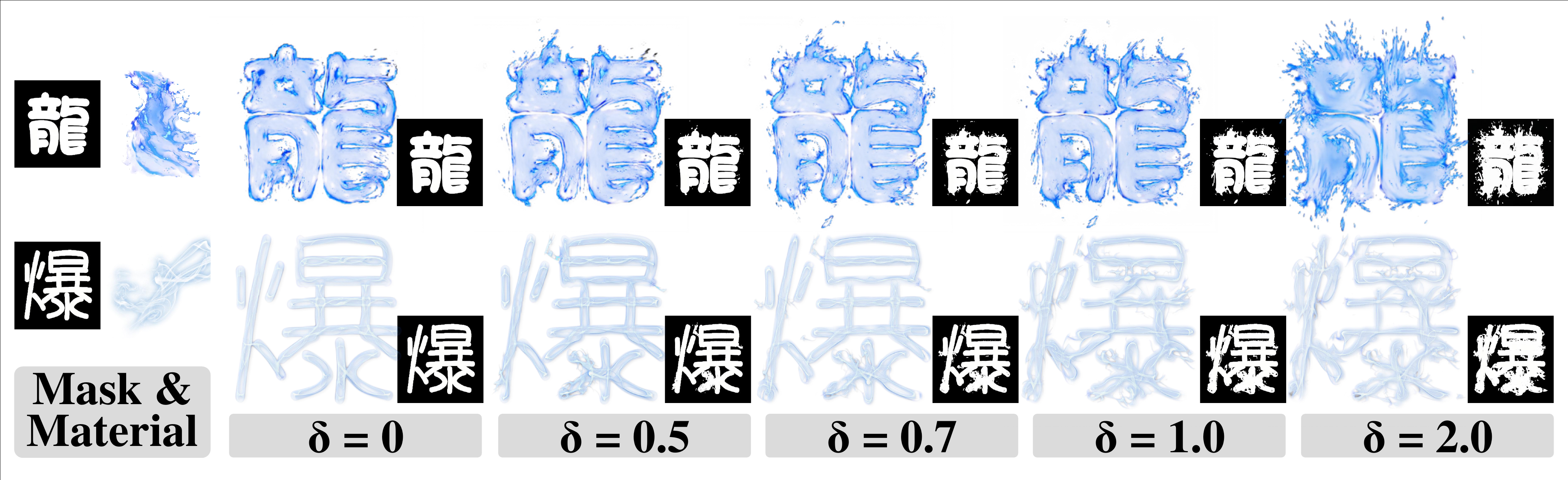}
    \caption{Boundary stylization controlled by deformation strength $\delta$.}
    \label{fig:exp_cfg}
\end{figure}

\begin{figure}[t]
    \centering
    \includegraphics[width=8.2cm, trim=2 2 2 2, clip]{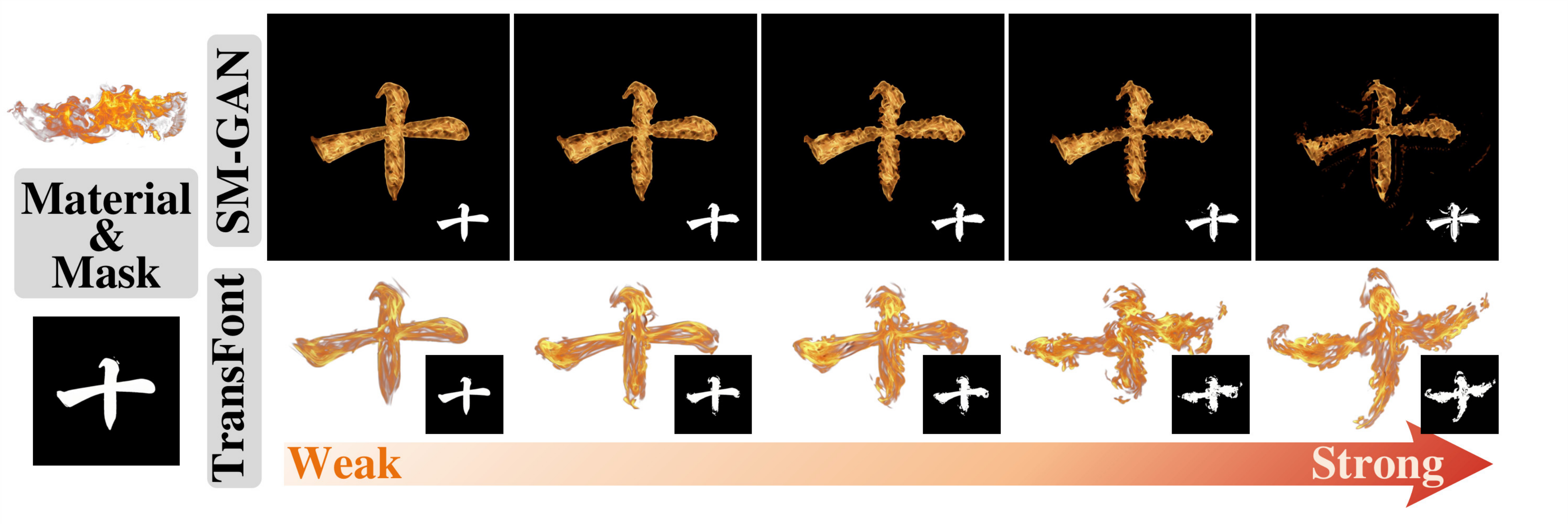}
    \caption{Comparison with SM-GAN on boundary stylization.}
    \label{fig:exp_shapematchinggan}
\end{figure}

\noindent
\textbf{Effectiveness of Boundary Stylization Guidance.}
We evaluate \emph{BSG} controllability by varying the deformation strength $\delta$
during inference. As shown in Figure~\ref{fig:exp_cfg}, \emph{BSG} enables a
continuous transition from structure preservation to material-aware boundary
deformation. Small $\delta$ preserves glyph geometry with subtle material variations, while
larger values introduce stronger stylization, such as flame-like protrusions
and irregular boundaries. This demonstrates that \emph{BSG} effectively balances
structural fidelity and stylistic expressiveness. 
We further compare \emph{BSG} with SM-GAN~\cite{yang2019controllable},
as shown in Figure~\ref{fig:exp_shapematchinggan}. While SM-GAN
provides deformation control within a predefined range, its variations are
mainly limited to contour warping and lack distinctive material-aware
structures. In contrast, \emph{BSG} learns a continuous deformation direction
from shape preservation to material stylization, enabling a broader deformation
range through $\delta$ and generating more realistic material-specific
boundary structures.

\begin{figure}[!h]
    \centering
    \includegraphics[width=8.2cm, trim=2 2 2 2, clip]{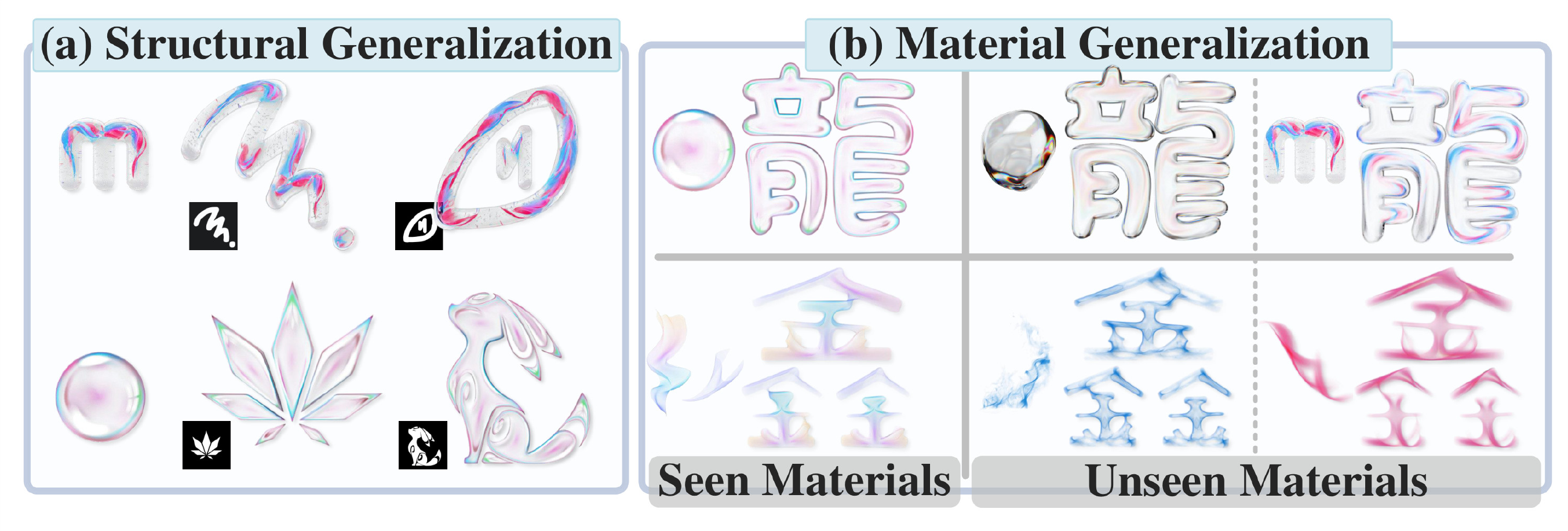}
    \caption{Generalization to complex shapes and unseen exemplars within the same material family.}
    \label{fig:exp_generalization}
\end{figure}

\subsection{Generalization Ability}
We evaluate the generalization ability of \emph{TransFont} from two
perspectives: structural generalization to unseen shapes and material
generalization to unseen reference exemplars. Despite being trained with only
a single RGBA exemplar, \emph{TransFont} transfers the learned transparent
style to diverse shapes. As shown in Figure~\ref{fig:exp_generalization}(a),
it preserves diverse and complex structures of logos and hand-drawn sketches
while maintaining consistent stylization. Moreover, \emph{TransFont} generalizes to
unseen exemplars within the same material family without additional training,
capturing consistent material characteristics such as color appearance and
transparency variations, as shown in Figure~\ref{fig:exp_generalization}(b).

\section{Conclusion}

In this paper, we present \emph{TransFont}, a framework for learning
transparent typography styles from a single RGBA exemplar with controllable
boundary stylization. \emph{TransFont} addresses the challenges of limited
transparent data, RGB-alpha alignment, and material-aware boundary variation
through a single-exemplar Data Engine, a unified appearance-transparency
generation strategy, and a Boundary Stylization Guidance mechanism. Extensive experiments demonstrate that \emph{TransFont} can generate
high-quality, composable RGBA typography, provide flexible control over
boundary stylization, and generalize to diverse shapes and unseen exemplars
within the same material family.

\section*{Acknowledgments}
This work was supported by National Natural Science Foundation of China (Grant No. 62506061), the Liaoning Provincial Doctoral Research Startup Fund Program (Grant No. 2026-BS-0059), Shanghai Key Laboratory of Intelligent Information Processing, Fudan University (Grant No. IIPL-2025-RD4-01), and Fundamental Research Funds for the Central Universities (Grant No. DUT25YG207).

\bibliography{aaai2027}


\end{document}